\documentclass{article}

\usepackage{microtype}
\usepackage{graphicx}
\usepackage{booktabs} 

\usepackage{hyperref}

\usepackage[accepted]{mlsys2025}

\usepackage{amsmath}
\usepackage{amssymb}
\usepackage[english]{babel}
\usepackage{amsthm}
\newtheorem{prop}{Proposition}
\usepackage{subcaption}
\usepackage{multirow}

\makeatletter
\newcommand*{\rsimdots}{%
  \mathrel{%
    \mathpalette\@rsimdots{}
  }%
}
\newcommand*{\@rsimdots}[2]{%
  \sbox0{$#1\sim\m@th$}%
  \sbox2{$#1\vcenter{}$}%
  \dimen@=.75\ht2\relax %
  \sbox2{$#1\cdot\m@th$}%
  \sbox2{%
    \rlap{\raisebox{\dimen@}{\copy2}}%
    \raisebox{-\dimen@}{\copy2}%
  }%
  \sbox2{$#1\rotatebox[origin=c]{-45}{\copy2}$}%
  \rlap{\hbox to \wd0{\hss\copy2\hss}}%
  \copy0 %
}
\makeatother

\mlsystitlerunning{FALQON-AMP: Noise Injection for Automatic MXFP8/NVFP4 Mixed-Precision in Fused LoRA}

\hypersetup{pdftitle={FALQON-AMP}, pdfauthor={Myeonghwan Ahn, Sungjoo Yoo}, pdfsubject={cs.LG}}
\begin{document}

\twocolumn[
\mlsystitle{FALQON-AMP: Noise Injection for Automatic MXFP8/NVFP4 Mixed-Precision in Fused LoRA}

\begin{mlsysauthorlist}
\mlsysauthor{Myeonghwan Ahn}{snu}
\mlsysauthor{Sungjoo Yoo}{snu}
\end{mlsysauthorlist}

\mlsysaffiliation{snu}{Department of Computer Science and Engineering, Seoul National University, Republic of Korea}

\mlsyscorrespondingauthor{Myeonghwan Ahn}{lightb0x@snu.ac.kr}
\mlsyscorrespondingauthor{Sungjoo Yoo}{sungjoo.yoo@gmail.com}

\vskip 0.3in

\begin{abstract}
Parameter-efficient fine-tuning (PEFT) methods have been introduced, including FALQON, which employs fused math and per-tensor FP8 matrix multiplication for efficient PEFT.
In this paper, we extend FALQON to per-layer mixed-precision over MXFP8 and NVFP4 formats.
We first present a framework that supports MXFP8 and NVFP4, and study its properties to suggest a strong baseline: MXFP8 Fprop, NVFP4 Dgrad and BF16 Wgrad.
We then introduce noise injection as a proxy for automating mixed-precision selection on top of the framework,
and show that it enables an efficient and consistent search over the per-layer Fprop datatype.
The proposed method requires a single additional fine-tuning run with noise injection,
costing \(1.16\text{--}1.19\times\) a plain fine-tuning run of the same length, paid once per (model, dataset) pair.
The following mixed-precision training achieves up to \(2.06\times\) speedup over QLoRA and 25\% less GPU memory than the strong baseline,
with benchmark results within the variance of uniform-precision counterparts.
\end{abstract}
]

\printAffiliationsAndNotice{}

\section{Introduction}
\label{sec:intro}
The size of large language models (LLMs) has increased~\cite{hoffmann2022trainingcomputeoptimallargelanguage,kim2026mixedprecisionscalinglaws}.
To train such models efficiently, parameter-efficient fine-tuning (PEFT) methods have been introduced~\cite{dettmers2023qloraefficientfinetuningquantized,choi2025falqonacceleratinglorafinetuning}.
In particular, FALQON~\cite{choi2025falqonacceleratinglorafinetuning} accelerates LoRA-style PEFT via fused forward math and FP8 matrix multiplication.
Its design, however, targets per-tensor FP8 and does not exploit block-scaled datatypes such as NVFP4 and MXFP8.

In this paper, we extend FALQON to NVFP4 and MXFP8.
First, we extend the framework to support NVFP4 and MXFP8.
The square-block FP8 weight backbone allows consistent representation of the weight during training, and covers the dynamic range of NVFP4 tensors.
Per-token outer scale recovers batch-invariance property affected by lower-precision datatype NVFP4.
On top of the framework, we propose a strong baseline: MXFP8 Fprop, NVFP4 Dgrad and BF16 Wgrad.
BF16 Wgrad yields accurate yet efficient matrix multiplication.
MXFP8 Fprop and NVFP4 Dgrad preserves model quality with speedup.

To push further on efficiency, we consider per-layer mixed-precision on Fprop and propose noise injection as an efficient and consistent solution.
The proposed method requires an additional intermediate fine-tuning with noise injection.
The overhead is \(16\text{--}19\%\) of a single fine-tune, a one-time cost per (model, dataset) pair.
Mixed-precision via noise injection yields consistently higher accuracy when the precision matters and higher worst-case accuracy.

The contribution of the paper is three-fold:
\begin{itemize}
    \item We propose the framework for mixed-precision training and a strong uniform-precision baseline.
    \item We propose noise injection as a proxy method that allows efficient search over exponential problem space.
    \item The per-layer mixed-precision solutions achieve further tradeoff across throughput and GPU memory while largely preserving model quality.
\end{itemize}

\section{Preliminary}
\label{sec:prelim}

\subsection{Notation}
\label{sec:notation}
In this paper, we consider training of linear layers.
We use shorthand \(\nabla_\text{X} \triangleq \partial\mathcal L/\partial \text{X}\) for gradient, and the inputs and output of each linear layer are \(X\in\mathbb R^{m\times k}\), \(W\in\mathbb R^{k\times n}\) and \(Y\in\mathbb R^{m\times n}\).
Low-rank adapters are \(A\in\mathbb R^{k\times r}\) and \(B\in\mathbb R^{r\times n}\).
We denote concatenated tensor as \([W\;A]\in\mathbb R^{k\times(n+r)}\).

We denote different matrix multiplications for each linear layer as follows: Fprop for forward computation, Dgrad to get gradient of input activation, and Wgrad to get gradient of the related weights.

We denote FP\texttt{n}\_e\texttt{E}m\texttt{M} as \texttt{n}-bit floating-point with \texttt{E}-bit exponent and \texttt{M}-bit mantissa.
For block-quantization datatypes, we consider NVFP4 and MXFP8.
NVFP4 comprises FP4\_e2m1 elements, FP8\_e4m3 block scale per 16 elements, and FP32 outer scale.
MXFP8 comprises FP8\_e4m3 elements, E8 power-of-two block scale per 32 elements, and optional FP32 outer scale.

We use shorthand to denote compute datatype used during training.
`F' and `D' refers to Fprop and Dgrad, respectively.
`M8' and `N4' refers to MXFP8 and NVFP4, respectively.
For example, `(FM8, DN4)' refers to Fprop in MXFP8, Dgrad in NVFP4,
and `(F(M8\texttt{|}N4), DN4)' refers to mixed-precision Fprop in MXFP8 or NVFP4, and Dgrad in NVFP4.

\(\eta\) denotes learning rate, and \(\lfloor\cdot\rceil\) integer rounding operator.
Lastly, \(q_\text{X}(\cdot)\) denotes quantization to datatype \(\text{X}\).

\subsection{Training math}
\label{sec:train_math}

\begin{table*}[t]
\caption{Training math of vanilla linear layer, QLoRA and FALQON.
Quantization functions are omitted for simplified presentation.}
\label{tab:train_math}
\vskip 0.1in
\begin{center}
\begin{small}
\begin{sc}
\begin{tabular}{lcccc}
\toprule
Method & Fprop & Dgrad & Wgrad, Weight update \\
\midrule
Vanilla & \(Y = XW\) & \(\nabla_X = \nabla_Y W^\top\) & \(\nabla_W = X^\top \nabla_Y\) \\
QLoRA & \(Y = X(\widehat W+AB)\) & \(\nabla_X = \nabla_Y (\widehat W + AB)^\top\) & \(\nabla_A = \nabla_{\widehat W+AB} B^\top,\;\nabla_B = A^\top\nabla_{\widehat W+AB}\) \\
FALQON & \(\left[Y\;XA\right] = X\left[\widetilde W\; A\right]\) & \(\nabla_X = \nabla_Y \widetilde W^\top\) & \(\nabla_B = (XA)^\top \nabla_Y;\quad\left(\widetilde W\leftarrow \widetilde W + AB;\;B\leftarrow\bold{0}\right)_\text{periodic}\) \\
\bottomrule
\end{tabular}
\end{sc}
\end{small}
\end{center}
\end{table*}

Table~\ref{tab:train_math} notates formulae to train linear layer for each training method.
Vanilla linear layer requires optimizer state for whole \(\nabla_W\).
Vanilla Adam-like optimizers~\cite{kingma2017adammethodstochasticoptimization,loshchilov2019decoupledweightdecayregularization} utilize first- and second-order moments \(m, v\) as internal state, requiring large amount of GPU memory during training~\cite{rajbhandari2020zeromemoryoptimizationstraining}.
PEFT methods reduce the size of optimizer state by freezing \(W\) and training low-rank adapters \(A, B\).
QLoRA reduces the volume of optimizer state to \(\nabla_A,\nabla_B\).
FALQON further fixes \(A\),
introduces fused math during Fprop to pre-compute \(XA\),
uses it to get \(\nabla_B\),
and updates FP8 weight backbone \(\widetilde W\) periodically via the gradient buffer \(B\).

In short, FALQON is a PEFT method with invariant \(\widetilde W = q_\text{FP8}(W + AB)\), with \(XA\) pre-computed during Fprop.

\section{Related works}
\label{sec:related_works}

\subsection{Fully-quantized training}
\label{sec:fqt}
Fully-quantized training (FQT) refers to methods that utilize quantization during training, especially lower-precision below BF16 or FP16.
FQT methods for NVFP4 have been introduced.
NVIDIA FQT recipes~\cite{nvidia2026pretraininglargelanguagemodels} use a per-tensor outer scale with random Hadamard transform (RHT) on the inputs of Wgrad.
Composer 2~\cite{research2026composer2technicalreport} uses NVFP4 forward pass and MXFP8 backward pass, with per-token outer scale on NVFP4 for batch-invariance.
FALQON~\cite{choi2025falqonacceleratinglorafinetuning} introduced fused forward and FP8 for efficient PEFT.

In this paper, we show that per-token outer scale is important for NVFP4 while FALQON math allows per-token outer scale in a consistent manner.

\subsection{Pseudo-quantization training}
\label{sec:pqt}
Pseudo-quantization training (PQT) refers to training with pseudo-quantization noise (PQN).
PQN refers to generalized form of actual quantization noise, and allows differentiable search over exponential search space of mixed-precision models.
DiffQ~\cite{défossez2022differentiablemodelcompressionpseudo} introduced noise injection to retain accuracy while reducing effective model size.
GaussWS~\cite{ahn2025gaussianweightsamplingscalable} introduced rounded normal as noise distribution to mitigate underflow of PQN during FQT.

In this paper, we adopt the concept of noise injection to get per-layer sensitivity as a proxy to determine per-layer Fprop datatype.

\section{Framework}
\label{sec:framework}
In this section, we introduce the framework that allows mixed-precision training where both MXFP8 and NVFP4 are allowed under FALQON math.
Section~\ref{sec:assumption} explains the domain of the problem covered in this paper.
Section~\ref{sec:backbone} introduces the format of weight backbone \(\widetilde W\) that allows exact sampling of MXFP8 weight in both reduction directions.
Section~\ref{sec:eff_lr} explains that effective learning rate \(\eta_\text{eff}\) depends on fixed value of low-rank adapter \(A\), to introduce scale rule on learning rate and initialization of \(A\).
Section~\ref{sec:per_token} shows that na\"ive application of NVFP4 leads to batch-variant behavior, while per-token outer scale that FALQON math mitigates the issue.
Section~\ref{sec:baseline} shows that Wgrad in BF16 with \((FM8, DN4)\) yields strong yet efficient results,
and suggests the setup as a strong baseline with uniform datatype.

\subsection{Coverage}
\label{sec:assumption}
The proposed framework assumes that both MXFP8 and NVFP4 are supported on the accelerator platform.
For example, the experimental results on this paper are based on Blackwell architecture GPUs, specifically RTX PRO 6000 Blackwell (RP6B) GPU in most cases.

With respect to the application and model architecture, we consider all linear layers in all transformer blocks of auto-regressive (AR) large language models (LLMs)~\cite{vaswani2023attentionneed}.
Specifically, we consider \(\{q, k, v, out\}\) projection layers on self-attention module,
and \(\{up, gate, down\}\) projection layers on feed-forward network (FFN) module.
Most experimental results are based on Qwen2.5 base models~\cite{qwen2025qwen25technicalreport}.

\subsection{Weight backbone}
\label{sec:backbone}
As described in Table~\ref{tab:train_math}, FALQON utilizes weight \(\widetilde W\) on Fprop and Dgrad.
The quantized weights for Fprop and Dgrad differ in their reduction axes.
Specifically, Fprop reduces along input dimension \(k\) while Dgrad reduces along output dimension \(n\).
FALQON used per-tensor FP8 as weight backbone, where each element is FP8\_e4m3 with fixed per-tensor FP32 scale.
It supports exact sampling of FP8 weight in both Fprop and Dgrad.

While per-tensor FP8 allows simple implementation, it is not an ideal backbone for sampling block-scaled weight.
For example, dynamic range of NVFP4 tensor \((6\cdot 448)/(0.5\cdot 2^{-9})\) is greater than that of per-tensor FP8 \(448/2^{-9}\).
We propose square-block FP8 as weight backbone where E8 scale is applied per \(32 \times 32\) FP8\_e4m3 elements.
It is special case of MXFP8 where adjacent 32 blocks share the value of E8 scale.
It allows exact sampling of MXFP8 weight in both directions of Fprop and Dgrad.

\subsection{Effective learning rate}
\label{sec:eff_lr}
Assuming simple optimizer like SGD, weight update via FALQON training can be represented as the following:
\begin{align}
W&\leftarrow W + AB\\
&\approx W -\eta A\sum\left((XA)^\top \nabla_Y\right)\\
&= W - \eta AA^\top \sum\left( X^\top\nabla_Y\right)
\end{align}

Recall \(\nabla_W = X^\top\nabla_Y\).
That is, LoRA training with fixed \(A\) effectively uses low-rank approximation of \(\nabla_W\) via the lens of \(AA^\top\).
Given \(A\sim \mathcal N(0,\sigma)\), diagonal elements \(\mathbb E[(AA^\top)_{ii}]=r\sigma^2>0\) while off-diagonal \(\mathbb E[(AA^\top)_{ij}\;|_{i\neq j}]=0\).

The scale via \(AA^\top\) yields effective learning rate \(\eta_\text{eff} = \eta r\sigma^2\) for optimizers without normalizer.
Adam optimizer normalizes \(\nabla_B\) such that \(\eta_\text{eff} = \eta r\sigma\).
We further introduce \(\kappa\) and set \(\sigma = \kappa / r\) to make \(\eta_\text{eff} = \eta\kappa\).

\subsection{Per-token outer scale}
\label{sec:per_token}
FALQON math allows per-token outer scale on \(X\) and \(\nabla_Y\) across train loop.
On Fprop, \(X\in\mathbb R^{m\times k}\) is reduced along the feature dimension \(k\) which allows per-token outer scale on \(X\).
On Dgrad, \(\nabla_Y\) is reduced along the feature dimension \(n\) which allows per-token outer scale on \(\nabla_Y\).
Wgrad is computed in BF16, as covered in Section~\ref{sec:baseline}, requiring no additional quantization on its inputs \(XA\) and \(\nabla_Y\).

\begin{table}[t]
\caption{Effect of outer scale granularity on token parity.
Per-tensor outer scale is used unless subscript \(_\text{tok}\) which uses per-token counterpart.
`Token parity' refers to exact match ratio of output tokens where output sequence under single batch is golden baseline.
`P@tok0' refers to token parity at the first output token, while `P@tok\([0,15]\)' at the first sequence of 16 output tokens.
Qwen2.5-14B model and 128 samples of GSM8k dataset with batch size of 16 is used.
}
\label{tab:token_parity}
\vskip 0.1in
\begin{center}
\begin{small}
\begin{sc}
\begin{tabular}{lccc}
\toprule
Method & Datatype & P@tok0 & P@tok\([0,15]\) \\
\midrule
QLoRA & BF16 & 0.9922 & 0.9688 \\
FALQON & FP8 & 0.9375 & 0.8125 \\
(FN4, DN4) & NVFP4 & 0.8203 & 0.5156 \\
(FN4, DN4) & NVFP4\(_\text{tok}\) & 1.0 & 0.9922 \\
\bottomrule
\end{tabular}
\end{sc}
\end{small}
\end{center}
\vskip -0.1in
\end{table}

Table~\ref{tab:token_parity} shows the token parity of each method.
QLoRA results in high token parity.
FALQON results in slight compromise in token parity, where 81.25\% of the first 16-token-sequence are exactly matched to batch-1 counterpart.
Adopting NVFP4 results in much lower token parity at 51.56\% on first 16-token-sequence.
Per-token outer scale recovers the property to achieve the highest token parity.
We use per-token outer scale by default on NVFP4 matrix multiplications across Fprop and Dgrad.

\subsection{Strong baseline}
\label{sec:baseline}
There are three different matrix multiplications on FALQON: Fprop, Dgrad and Wgrad.

\begin{table}[t]
\caption{Train latency in number of seconds per compute datatype of Wgrad \(\nabla_B = (XA)^\top \nabla_Y\).
Qwen2.5-14B model, \(m=5120,\;r=32\), MXFP8 Fprop and NVFP4 Dgrad is used.
}
\label{tab:wgrad_dtype}
\vskip 0.1in
\begin{center}
\begin{small}
\begin{sc}
\begin{tabular}{lcccc}
\toprule
Datatype & End-to-end & Backward \\
\midrule
BF16 & 904.3 \((1.0\times)\) & 531.8 \((1.0\times)\) \\
NVFP4 & 977.5 \((1.081\times)\) & 610.6 \((1.148\times)\) \\
MXFP8 & 1037.5 \((1.147\times)\) & 653.1 \((1.228\times)\) \\
\bottomrule
\end{tabular}
\end{sc}
\end{small}
\end{center}
\vskip -0.1in
\end{table}

First, consider Wgrad \(\nabla_B = (XA)^\top \nabla_Y\).
The number of floating-point operations (FLOPs) on Wgrad \((mnr)\)  is order of magnitude smaller than those on Fprop \((mk(n+r))\) and Dgrad \((mkn)\).
Table~\ref{tab:wgrad_dtype} shows that the overall latency is shorter with BF16, compared to MXFP8 or NVFP4 counterparts.
Additional GPU memory access to quantize the inputs requires more time than it  reduces with quantized matrix multiplication.
We use BF16 Wgrad by default.

\begin{table}[t]
\caption{Effect of datatype on Fprop and Dgrad.
Qwen2.5-14B model is trained on MetaMathQA dataset and evaluated on GSM8k and MATH-500 dataset.
`ms/step' refers to latency per train step in milliseconds.
`Loss' refers to average of last 7 train loss values.
}
\label{tab:precision_factorial}
\setlength{\tabcolsep}{3pt}
\vskip 0.1in
\begin{center}
\begin{small}
\begin{sc}
\begin{tabular}{lcccc}
\toprule
Datatype & ms/step & Loss & GSM8k & MATH-500 \\
\midrule
(FM8, DM8) & 1849 & 0.164 & 79.61 & 67.00 \\
(FM8, DN4) & 1547 & 0.166 & 80.21 & 67.00 \\
(FN4, DM8) & 1593 & 0.279 & 76.35 & 59.40 \\
(FN4, DN4) & 1290 & 0.274 & 74.53 & 61.80 \\
\bottomrule
\end{tabular}
\end{sc}
\end{small}
\end{center}
\vskip -0.1in
\end{table}

Given fixed Wgrad in BF16, consider Fprop and Dgrad.
Table~\ref{tab:precision_factorial} shows the effect of datatypes of Fprop and Dgrad during FALQON training.
Larger portion of NVFP4 reduces train time.
Specifically, converting datatype from MXFP8 to NVFP4 reduces latency of each training step by \(\approx 15\%\), for each of Fprop and Dgrad.
In terms of quality, application of NVFP4 on Fprop is much more sensitive than Dgrad counterpart.

We propose \((FM8, DN4)\) as strong baseline.
It accelerates training by \(\approx 16\%\) while matching the quality of (FM8, DM8) on 14B.
Further results in Table~\ref{tab:main-quality} suggest that (FM8, DN4) stays within seed variance of baseline FALQON.

\section{Method}
\label{sec:method}

\subsection{Problem and motivation}
\label{sec:problem}
The strong baseline \((FM8, DN4)\) as proposed in Section~\ref{sec:baseline} allows good tradeoff between throughput and quality.
To increase the efficiency further, we consider granular mixed-precision on Fprop.

\begin{figure}
    \centering
    \includegraphics[width=\linewidth]{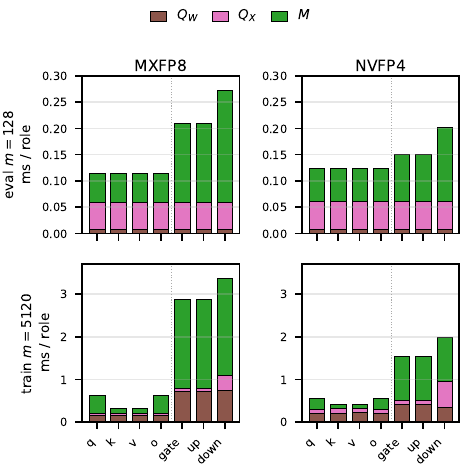}
    \caption{Per-layer Fprop latency on Qwen2.5-32B model and RP6B GPU.
    \(Q_W, Q_X\) denotes weight and input activation quantization.
    \(M\) denotes matrix multiplication.
    The quantized weights are cached during evaluation, such that the latency of quantizing weights on upper row is near zero.
    }
    \label{fig:layer_latency}
    \vspace{0.1in}
\end{figure}

See Figure~\ref{fig:layer_latency}.
It suggests that converting some of the Fprop computation from MXFP8 to NVFP4 can reduce the latency, especially for the layers in FFN module.

Specifically, we leverage the framework to explore per-layer mixed-precision of \{MXFP8, NVFP4\}.
For example, given \(L\) total layers in given model, some of the quality-sensitive layers can adopt MXFP8 Fprop while the others adopt NVFP4.
The problem space of deciding datatype out of MXFP8 and NVFP4 for each of \(L\) layers is exponential at \(O(2^L)\).
The research question that this paper tries to answer is:
`how to determine per-layer Fprop datatype in an efficient, scalable and consistent way?'.

One easy way to reduce the search space is to share recipe across layers of same or similar type.
For example, we can force to share datatype for each of \(\{q,k,v,out,up,gate,down\}\) projection layers across whole model.
It reduces the size of the search space from \(\gtrsim 2^{100}\) to \(2^7\).

However, there are at least two problems on the manual search.
First, the search is inefficient.
Given FALQON math where the model is trained in the given quantized form, we need to fine-tune the model for \(2^7=128\) times.
Second, the solution found is not guaranteed to be optimal.
Reduction of the problem space is based on assumption that the same type of projection layer has similar quantization sensitivity across the model.

We need an efficient, scalable and consistent solution to the per-layer mixed-precision problem.

\subsection{Noise injection}
\label{sec:noise_injection}
We propose noise injection as a solution to the per-layer mixed-precision problem.

\begin{figure*}
    \centering
    \includegraphics[width=\linewidth]{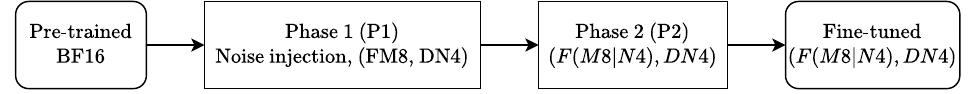}
    \caption{Proposed 2-phase training.
    Phase 1 adopts noise injection with fixed (FM8, DN4) computation.
    Phase 2 uses fixed, mixed-precision (F(M8\texttt{|}N4), DN4) datatype without noise injection.}
    \label{fig:pipeline}
    \vspace{0.1in}
\end{figure*}

As depicted on Figure~\ref{fig:pipeline},
the training comprises 2 phases where the first phase utilizes noise injection on fixed (FM8, DN4) setup
and the second phase uses fixed, per-layer mixed-precision Fprop without noise injection.

The noise injection is applied during phase 1 training on the input activation \(X\) of all linear layers of all transformer blocks in the model, to target NVFP4.
\begin{align}
\hat X &= X+R\cdot s &&\in \mathbb R^{m\times k} \label{eq:fwd1} \\
s &= \alpha\cdot 2^{1-b} &&\in \mathbb R^{m\times \lceil k/16\rceil} \label{eq:fwd2} \\
\alpha &= \max(|X|) &&\in\mathbb R^{m\times \lceil k/16\rceil}
\end{align}
where
\(b\in\mathbb R^{1\times \lceil k/16\rceil}\) is per-NVFP4-block bitwidth parameter,
\(\alpha\) is per-NVFP4-block absolute maximum of input activation \(X\),
and \(R\in\mathbb R^{m\times k}\) is unit noise.
\(R\cdot s\) is referred to pseudo-quantization noise (PQN) that mimics actual quantization noise of \(b\)-bit integer.

The \(\hat X\) is further quantized to MXFP8 to be consumed by the following matrix multiplication.
We assume straight-through estimator (STE)~\cite{bengio2013estimatingpropagatinggradientsstochastic} on the quantization function \(q_{M8}\left(\hat X\right)\) during phase 1, and \(q_{M8}(X), q_{N4}(X)\) during phase 2.

For the noise distribution of \(R\),
we use approximated rounded normal \(R\rsimdots \lfloor\mathcal N(0,1)/2\rceil\),
as described in GaussWS~\cite{ahn2025gaussianweightsamplingscalable}.
It allows larger range of \(b\) that mitigates underflow of PQN at \(q_\text{M8}\left(\hat X\right)\).

The corresponding backward computation is:
\begin{align}
S_{t,g} &= \sum_{j\in\mathcal B_g} R_{t,j}\,(\nabla_{\hat X})_{t,j}
&&\in \mathbb R^{m\times\lceil k/16\rceil} \label{eq:bwd1}\\
(\nabla_b)_g &= -\ln 2\cdot 2^{1-b_g}\sum_{t=1}^{m} \alpha_{t,g}\, S_{t,g}
&&\in \mathbb R^{1\times\lceil k/16\rceil} \label{eq:bwd2}
\end{align}
where \(j\in\mathcal B_g\) is index of NVFP4-block \(g\) with \(|\mathcal B_g| = 16\).

In addition to the forward and backward formulae above, we introduce additional loss on \(b\), with the corresponding hyperparameter \(\lambda\):
\begin{align}
\mathcal L &= \mathcal L_\text{task} + \lambda \mathcal L_{b} \label{eq:loss1}\\
\mathcal L_b &= \frac{
  \sum_{l\in\mathcal I}{w_l \bar e_l}
}
{
\sum_{l\in\mathcal I}{w_l}
} \label{eq:loss2} \\
\bar e_l &= \text{mean}_{l\in\mathcal I, g}\left| b_{l,g}-b_\text{min}\right| \label{eq:loss3}
\end{align}
where \(w_l\) is number of weight elements for the following linear layer,
\(\mathcal I\) is set of noise injection layers,
and \(b_\text{min}\) is hyperparameter for minimum value of bitwidth parameter \(b\).
Note that \(w_l\) is proportional to the number of floating-point operations (FLOPs).
The FLOPs-proportional definition of \(\mathcal L_b\) is consistent to experimental result in Section~\ref{sec:problem} that acceleration of NVFP4 over MXFP8 favors large matrix multiplications.

\subsection{Bitwidth parameter}
\label{sec:bit-param}

During phase 1 training, the bitwidth parameter \(b\) is trained.
We argue approximate, yet absolute baseline noise level \(b\) for the NVFP4 and MXFP8 datatypes.
Floating-point comprises uniform ranges \([2^n, 2^{n+1})\) for \(n\in\mathbb Z\), such that there exists minimum and maximum \(b\) that each block of MXFP8 or NVFP4 allows.
Consider the minimum \(b\) that MXFP8 casting implies and the maximum \(b\) for NVFP4.

\begin{prop}
With respect to \(\max(|X|)\),
the quantization noise of \(q_\text{M8}(X)\)
corresponds to PQN with \(b\in[4, 5)\).
\label{th:fp8}
\end{prop}
\begin{proof}
Given \(X\neq \bold 0\),
\(\exists n\in\mathbb Z\;:\;\max(|X|)\in(2^n, 2^{n+1}]\) where the unit in the last place (ULP) of the range \((2^n, 2^{n+1}]\) is \(2^{n-3}\) via 3-bit mantissa of FP8\_e4m3.
Given \(s=\max(|X|)\cdot 2^{1-b}=2^{n-3}\),
\(\max(|X|)=2^{n+1}\) yields \(b=5\), and \(\max(|X|)=2^n\) yields \(b=4\).
\end{proof}

\begin{prop}
With respect to the smallest ULP,
the quantization noise of \(q_\text{N4}(X)\) where \(\max(|X|)\) is scaled to \(\pm 6.0\)
corresponds to PQN with \(b\approx 4.585\).
\label{th:fp4}
\end{prop}
\begin{proof}
\(\max(|X|)\) for each block is scaled to \(\pm 6.0\) and the smallest ULP is 0.5 in FP4.
The FP4-scaled, smallest ULP is \(s\cdot\frac{6.0}{\max(|X|)} = 6.0\cdot 2^{1-b} = 0.5\),
which yields \(b=\log_{2}{24}\approx 4.585\).
\end{proof}

Propositions~\ref{th:fp8} and \ref{th:fp4} suggest that the actual quantization noise of MXFP8 casting corresponds to PQN with \(b\ge 4\),
while that of NVFP4 casting corresponds to \(b \lesssim 4.585\).
We set \(b_\text{min}=3.5\) and initialize the bitwidth parameter as \(b=5.5\cdot \bold{1}\).

\subsection{Per-layer datatype decision}
\label{sec:dtype-decision}

\begin{figure*}[tb]
    \centering
    \begin{subfigure}[b]{0.48\textwidth}
        \includegraphics[width=\linewidth]{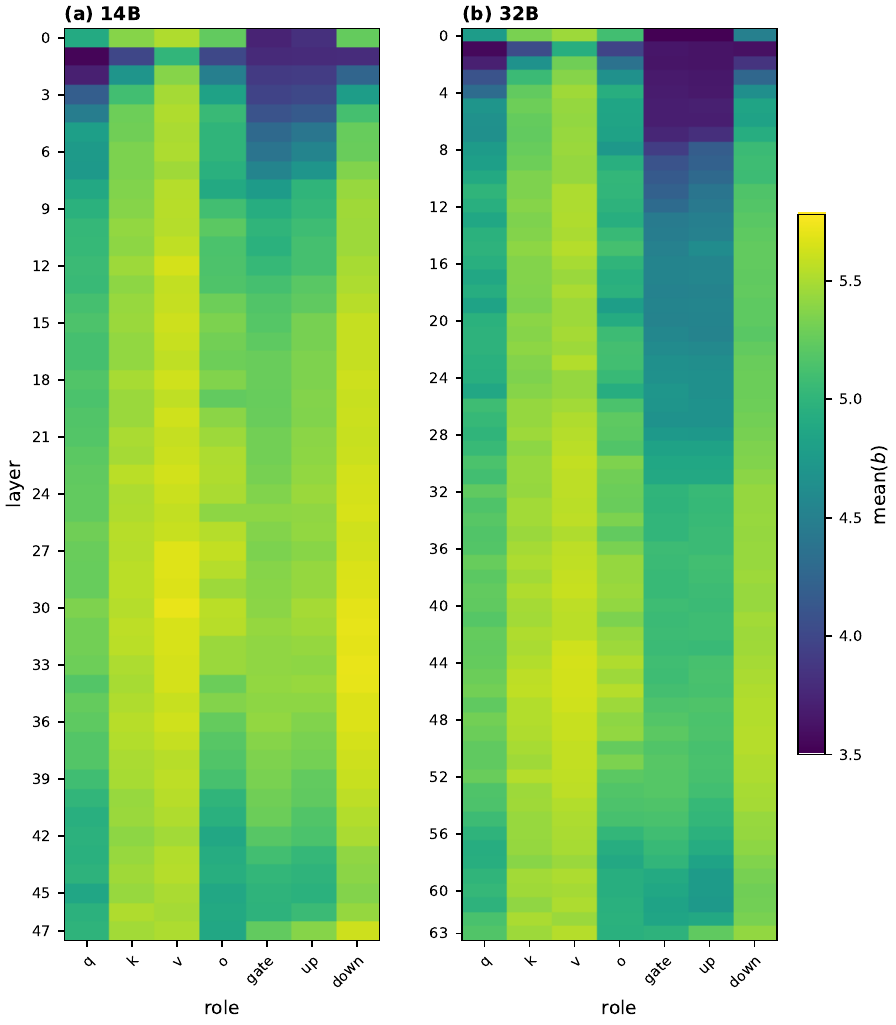}
        \caption{Trained on MetaMathQA dataset}
        \label{fig:bit-per-layer-math}
        \vspace{0.1in}
    \end{subfigure}
    \begin{subfigure}[b]{0.48\textwidth}
        \includegraphics[width=\linewidth]{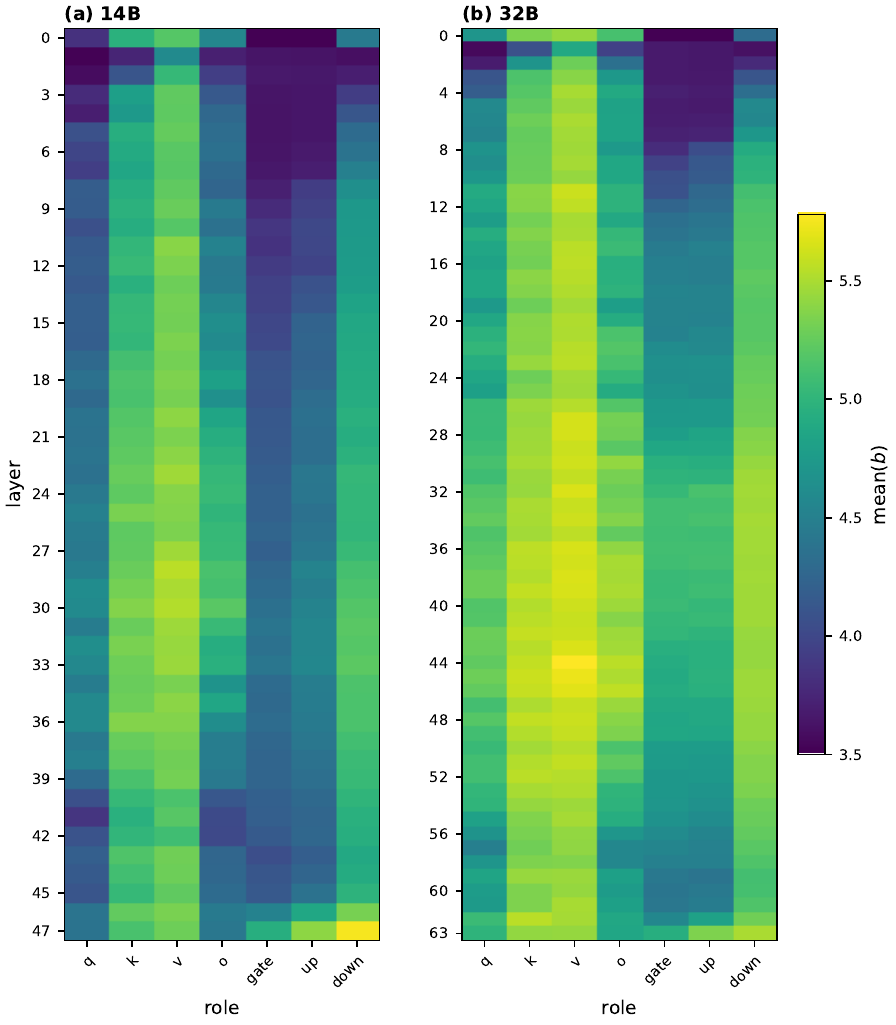}
        \caption{Trained on CodeFeedback dataset}
        \label{fig:bit-per-layer-code}
        \vspace{0.1in}
    \end{subfigure}
    \caption{Resulting bitwidth \(\text{mean}(b)\) of Qwen2.5-\{14B,32B\} models.
    }
    \label{fig:bit-per-layer}
    \vspace{0.1in}
\end{figure*}

After phase 1 training, \(b\) is obtained per \(g\) for each layer.
Refer to Figure~\ref{fig:bit-per-layer} for visualization on actual \(b\).
Given that the proposed PQN is based on quantization noise of integer casting,
we need measures to decide NVFP4 or MXFP8 per layer based on \(b\).

We introduce threshold \(\tau\) for that, where layers with \(\text{mean}(b)<\tau\) employ NVFP4.
Consider floating \(\tau\) that achieves target NVFP4 FLOPs ratio for the given model.
Assuming that layer with lower \(\text{mean}(b)\) is more robust to greater quantization noise,
we use the resulting \(\text{mean}(b)\) as a proxy to rank per-layer sensitivity.
Given that, we can conduct binary search on the value of \(\tau\) to achieve target NVFP4 FLOPs ratio.

\subsection{Overhead}
\label{sec:kernel}
Equations~\ref{eq:fwd1}, \ref{eq:fwd2}, \ref{eq:bwd1}, and \ref{eq:bwd2} yield compute overhead and per-layer temporary memory overhead by themselves.
In addition, they imply overhead on memory that accumulates across stacked layers during training, via \texttt{save\_for\_backward}.
Equations~\ref{eq:bwd1} and \ref{eq:bwd2} require \(R\) and \((\alpha, b)\), respectively,
where \(R\in\mathbb R^{m\times k}\) and \(\alpha\in\mathbb R^{m\times \lceil k/16\rceil}\) are larger in volume compared to \(b\in\mathbb R^{1\times \lceil k/16\rceil}\).

The same \(R\) can be reproduced via the same seed value and the generation can be efficiently done in a fused Triton kernel.
We store only the seed value and reproduce the same \(R\) during backward.
On the other hand, \(\alpha\) cannot be reproduced during backward computation, given that FALQON stores reduced \(XA\) in place of whole \(X\).
The volume of \(\alpha\) with \(m=5120\) is \(\approx 1.27\) GiB for Qwen2.5-14B model, and \(\approx 2.23\) GiB for Qwen2.5-32B model.

In summary, the additional memory overhead by introducing noise injection is
\(\alpha\in\mathbb R^{m\times \lceil k/16\rceil}\) accumulated across stacked layers in the model,
and ephemeral buffers to store \(\hat X\) temporarily per layer.

\subsection{Implementation detail}
\label{sec:impl_detail}
The forward and backward computations for noise injection are implemented in a single fused kernel for each.
Specifically, the forward kernel fuses \(R\) generation and PQN addition to return \(\hat X, \alpha\) as output.
The backward kernel fuses \(R\) generation and the reduction to return \(\nabla_b\) as output.

Update of square-block weight backbone \(\widetilde W\leftarrow \widetilde W + AB\) is implemented in a separate fused Triton kernel.
It avoids materializing high-precision \(AB\in\mathbb R^{k\times n}\) on GPU memory and reduces the number of GPU memory access,
to allow efficient update of weight backbone in the square-block format.
Power-of-two scale per square block gets updated when the absolute maximum value of the block crosses power-of-two boundary.
This is in contrast to FALQON~\cite{choi2025falqonacceleratinglorafinetuning} where the FP32 outer scale is fixed.

We implemented MXFP8 and NVFP4 matrix multiplication kernels in CUTLASS to maximize the throughput and allow epilogue with granular outer scale.
We find matrix multiplication kernels in CUTLASS much more efficient than Triton counterparts, especially when the inputs are MXFP8 or NVFP4.
Current version of CUTLASS matmuls in MXFP8 or NVFP4 require swizzled input layout.
That is, square-block weight backbone needs another pass to be used as MXFP8 CUTLASS matmul and cannot be used as-is.
The quantization overhead can be significant especially during evaluation.

We cache the quantized weights by default during evaluation.
During training, however, we do not cache the quantized weights except for (FN4, DN4) baseline.
Caching quantized weights yield non-trivial overhead on GPU memory, such that it risks out-of-memory (OOM) for some of 32B model training.
Microbenchmark result at Figure~\ref{fig:layer_latency} justifies the decision.
Specifically, the latency of quantizing weight is not dominant during training.
On the other hand during evaluation, the latency of quantizing weights would have dominated the total latency if the weights were not cached.

\section{Experimental results}
\label{sec:results}
This section introduces and validates properties of the proposed method.
Section~\ref{sec:setup} explains the experimental setup.
Section~\ref{sec:quality} summarizes benchmark results.
Section~\ref{sec:overhead_actual} introduces system metrics, comparing the proposed method to the baseline methods during training and evaluation.
Section~\ref{sec:sensitivity} validates the per-layer datatype decision via noise injection.
Section~\ref{sec:ablation} shows the properties of noise injection training, including reusability of \(b\) and \(W\), and length of the 2-phase training.

\subsection{Experimental setup}
\label{sec:setup}
We consider Qwen2.5-14B and -32B models on RTX PRO 6000 Blackwell (RP6B) GPU.
Every training and evaluation jobs use a single GPU.

For training, we consider
MetaMathQA~\cite{yu2024metamathbootstrapmathematicalquestions} as training dataset for math domain
and CodeFeedback~\cite{zheng2025opencodeinterpreterintegratingcodegeneration} for code domain.
Each microbatch packs two 2560-token rows of greedily packed multi-document sequences.
We accumulate gradients over 7 (MetaMathQA) and 15 (CodeFeedback) microbatches per optimizer update, so that 10k samples constitute one training phase.

By default, we use 10k samples for each of phase 1 and phase 2 training.
For phase 2 training, we may use determined per-layer Fprop datatype (F(M8\texttt{|}N4), DN4) only, or additionally use the trained weights \(\widetilde W\).
We use per-layer Fprop datatype only and train \(\widetilde W\) from scratch unless otherwise specified.

For evaluation, we consider GSM8k~\cite{cobbe2021gsm8k} and MATH-500~\cite{lightman2023lets} for math domain,
HumanEval~\cite{chen2021evaluating} and MBPP~\cite{austin2021program} for code domain.
The evaluation is done in continuous batching with batch size of 128 unless otherwise specified.

For hyperparameters, we use \(\eta_\text{eff} = 3.0\times 10^{-4}\) and \(r=\kappa=32\) by default,
such that \(\eta=9.375\times 10^{-6}\) and \(A\sim\mathcal N(0,1)\).
For phase 1 training with noise injection, we use \(\lambda=0.04\) and separate learning rate \(\eta_b=0.02\) for the bitwidth parameter \(b\).

For mixed-precision, we consider baseline \(\tau=4.585\) and floating \{`low', `mid', `high'\} for NVFP4 FLOPs ratio of \{0.2, 0.63, 0.9\}.

\subsection{Benchmark results}
\label{sec:quality}
\begin{table*}[tb]
\caption{Benchmark results of Qwen2.5-\{14B,32B\} models, finetuned on math domain.
The reported accuracy numbers are mean and standard deviation over 3 different training runs.
`\(\rho(FN4)\)' refers to FLOPs ratio of NVFP4 over Fprop layers in the given model.
}
\label{tab:main-quality}
\vskip 0.1in
\begin{center}
\begin{small}
\begin{sc}
\begin{tabular}{l cccc cccc}
\toprule
 & \multicolumn{4}{c}{14B} & \multicolumn{4}{c}{32B} \\
\cmidrule(lr){2-5} \cmidrule(lr){6-9}
Method & GSM8k & MATH-500 & \(\tau\) & \(\rho(FN4)\) & GSM8k & MATH-500 & \(\tau\) & \(\rho(FN4)\) \\
\midrule
QLoRA & 80.4\(\pm0.2\) & 63.5\(\pm0.7\) & -- & 0 & 81.6\(\pm0.1\) & 63.1\(\pm1.3\) & -- & 0 \\
FALQON & 80.8\(\pm1.4\) & 68.0\(\pm0.5\) & -- & 0 & 76.1\(\pm0.6\) & 57.8\(\pm1.2\) & -- & 0 \\
(FM8, DN4) & 80.5\(\pm0.4\) & 67.5\(\pm1.2\) & -- & 0 & 73.7\(\pm2.9\) & 59.1\(\pm1.2\) & -- & 0 \\
(FN4, DN4) & 76.5\(\pm0.5\) & 58.0\(\pm1.8\) & -- & 1 & 69.1\(\pm2.0\) & 58.1\(\pm1.2\) & -- & 1 \\
Ours, abs & 79.8\(\pm 0.8\) & 65.2\(\pm2.1\) & 4.585 & 0.103 & 76.4\(\pm3.1\) & 59.5\(\pm1.4\) & 4.585 & 0.22 \\
Ours, low & 80.3\(\pm1.0\) & 65.5\(\pm0.8\) & 4.988 & 0.20 & 77.5\(\pm2.5\) & 59.0\(\pm1.6\) & 4.535 & 0.20 \\
Ours, mid & 80.1\(\pm1.1\) & 65.2\(\pm2.1\) & 5.385 & 0.63 & 76.6\(\pm2.1\) & 59.3\(\pm1.8\) & 5.141 & 0.65 \\
Ours, high & 76.1\(\pm1.8\) & 57.9\(\pm4.0\) & 5.607 & 0.90 & 70.9\(\pm7.7\) & 56.8\(\pm1.2\) & 5.477 & 0.95 \\
\bottomrule
\end{tabular}
\end{sc}
\end{small}
\end{center}
\vskip -0.1in
\end{table*}

Table~\ref{tab:main-quality} reports detailed benchmark results.
The proposed method allows fine-grained tradeoff between speed and quality.
Especially, it yields mixed-precision models whose quality is comparable to FALQON, except for `high' variant.

On 14B model, MATH-500 accuracy is affected more by precision.
It ranges over 10 percent points, maximum at 68.0\% and minimum at 57.9\%.
NVFP4 Fprop ratio greater than 0.2 consistently yields high standard deviation \(\ge 1.8\).

\subsection{System metrics}
\label{sec:overhead_actual}
\begin{table*}[tb]
\caption{System metrics for different training methods.
`Time' refers to end-to-end training time in number of minutes.
`Mem' refers to peak allocated GPU memory in GiB.
`Speedup' refers to relative speed over QLoRA.
\(^\dagger\) caches quantized Fprop NVFP4 weights and reuses them for gradient accumulation steps.
}
\label{tab:system_metrics}
\vskip 0.1in
\begin{center}
\begin{small}
\begin{sc}
\begin{tabular}{l ccc ccc}
\toprule
 & \multicolumn{3}{c}{14B} & \multicolumn{3}{c}{32B} \\
\cmidrule(lr){2-4} \cmidrule(lr){5-7}
Method & Time (min) & Speedup & Mem (GiB) & Time (min) & Speedup & Mem (GiB) \\
\midrule
QLoRA & 24.3 & \(1.0\times\) & 30.6 & 49.4 & \(1.0\times\) & 42.7 \\
FALQON & 20.6 & \(1.18\times\) & 28.6 & 41.0 &\(1.20\times\) & 47.0 \\
(FM8, DN4) & 13.9 & \(1.75\times\) & 39.5 & 25.3 & \(1.95\times\) & 74.7 \\
(FN4, DN4)\(^\dagger\) & 11.0 & \(2.21\times\) & 35.8 & 18.7 & \(2.64\times\) & 64.0 \\
Phase 1 & 16.5 & \(1.47\times\) & 39.6 & 29.3 & \(1.69\times\) & 74.7 \\
Phase 2 (abs) & 15.5 & \(1.57\times\) & 38.3 & 28.5 & \(1.73\times\) & 68.2 \\
Phase 2 (low) & 14.1 & \(1.72\times\) & 37.1 & 25.5 & \(1.94\times\) & 68.9 \\
Phase 2 (mid) & 14.0 & \(1.74\times\) & 31.8 & 24.0 & \(2.06\times\) & 55.9 \\
Phase 2 (high) & 13.6 & \(1.79\times\) & 28.7 & 23.3 & \(2.12\times\) & 47.2 \\
\bottomrule
\end{tabular}
\end{sc}
\end{small}
\end{center}
\vskip -0.1in
\end{table*}

\begin{table*}[tb]
\caption{System metrics for evaluation on Qwen2.5-\{14B,32B\} models.
Tokens per second for prefill and decode are reported.
`Mem' refers to peak allocated GPU memory in GiB.
\(\mathbf{Bold}\) and \(\mathit{italic}\) typefaces notate the best and the second to the best results for the metric across methods.
}
\label{tab:system_metrics_eval}
\setlength{\tabcolsep}{3pt}
\vskip 0.1in
\begin{center}
\begin{small}
\begin{sc}
\begin{tabular}{l ccc ccc ccc ccc}
\toprule
 & \multicolumn{6}{c}{14B} & \multicolumn{6}{c}{32B} \\
 & \multicolumn{3}{c}{batch=1} & \multicolumn{3}{c}{batch=128} & \multicolumn{3}{c}{batch=1} & \multicolumn{3}{c}{batch=128} \\
\cmidrule(lr){2-4} \cmidrule(lr){5-7} \cmidrule(lr){8-10} \cmidrule(lr){11-13}
Method & Prefill & Decode & Mem & Prefill & Decode & Mem & Prefill & Decode & Mem & Prefill & Decode & Mem \\
\midrule
QLoRA & 3680.5 & \(\mathit{18.2}\) & \(\mathbf{10.0}\) & 8233.7 & 1738.3 & \(\mathbf{28.3}\) & 1742.4 & \(\mathbf{14.5}\) & \(\mathbf{19.3}\) & 3904.6 & 898.4 & \(\mathbf{40.5}\) \\
FALQON & 3669.0 & \(\mathbf{18.5}\) & 15.8 & 8835.0 & 2363.4 & 34.1 & 3093.5 & 10.4 & 33.0 & 4745.6 & 1292.2 & 54.2 \\
(FM8, DN4) & \(\mathbf{4661.4}\) & 15.8 & 16.5 & 13387.1 & \(\mathit{2389.7}\) & 34.7 & \(\mathit{3165.7}\) & 10.4 & 34.4 & 5753.4 & \(\mathit{1651.4}\) & 55.6 \\
(FN4, DN4) & 4639.0 & 18.0 & \(\mathit{10.6}\) & \(\mathbf{17453.1}\) & 2170.6 & \(\mathit{28.9}\) & \(\mathbf{3469.8}\) & \(\mathit{13.0}\) & \(\mathit{20.6}\) & \(\mathbf{9649.4}\) & 1543.0 & \(\mathit{41.9}\) \\
Ours, abs & \(\mathit{4649.9}\) & 13.3 & 15.9 & 13769.6 & \(\mathbf{2419.1}\) & 34.1 & 2872.8 & 9.5 & 31.3 & 6432.8 & 1622.1 & 52.6 \\
Ours, low & 4315.2 & 14.9 & 13.4 & 15288.4 & 2016.4 & 31.7 & 3032.4 & 10.5 & 26.5 & 7813.1 & \(\mathbf{1652.2}\) & 47.7 \\
Ours, mid & 4234.9 & 15.0 & 12.8 & 15699.9 & 2030.9 & 31.1 & 2998.4 & 10.6 & 25.6 & 8170.5 & 1606.0 & 46.8 \\
Ours, high & 4400.8 & 16.8 & 11.2 & \(\mathit{16999.1}\) & 2071.9 & 29.4 & 3062.1 & 11.4 & 21.3 & \(\mathit{9401.1}\) & 1553.0 & 42.6 \\
\bottomrule
\end{tabular}
\end{sc}
\end{small}
\end{center}
\vskip -0.1in
\end{table*}

Table~\ref{tab:system_metrics} compares training latency and GPU memory usage for different PEFT methods.
While the FALQON paper claims \(3\times\) speedup over QLoRA at \(m\le 528\), the speedup is limited at 18-20\% in our setup \(m\le 5120\).

The proposed strong baseline (FM8, DN4) yields substantial speedup over QLoRA and FALQON.
Phase 1 training with noise injection incurs 15.8--18.7\% relative overhead on train time compared to (FM8, DN4) baseline, with smaller overhead on larger models.
Train time of mixed-precision phase 2 is similar to (FM8, DN4) baseline while it gets shorter with larger portion of NVFP4.
Both the overhead of noise injection and general speedup consistently favors larger model.

The strong baseline (FM8, DN4) uses much more memory than FALQON.
The (FN4, DN4) baseline is the fastest with the quantized weights \(q_{N4}\left(\widetilde W\right)\) cached.
Comparing `high' to (FN4, DN4) suggests the effect of caching the quantized weights:
\(\approx 23.6\text{--}24.6\%\) speedup at the cost of 0.5 byte per weight element of the model.

Table~\ref{tab:system_metrics_eval} reports metrics during evaluation.
Matrix multiplication in NVFP4 consistently helps prefill throughput.
Prefill throughput of mixed-precision models increase as the number of NVFP4 layers increase.
On the other hand, the contribution of NVFP4 during decode is limited.
(FN4, DN4) results in high decode throughput in single batch, while (FM8, DN4) is the fastest on batched decode.

QLoRA is the most memory-efficient, with (FN4, DN4) a close second.
Memory usage of mixed-precision models are in between the (FM8, DN4) and (FN4, DN4) baselines, gradually decreasing as the number of NVFP4 layers increase.

In summary, the proposed method allows faster training and prefill compared to conventional baselines QLoRA and FALQON.
The proposed method allows training as fast as strong baseline (FM8, DN4) while using less GPU memory during phase 2 training and evaluation.

\subsection{Per-layer datatype decision}
\label{sec:sensitivity}

Figure~\ref{fig:bit-per-layer} visualizes the resulting bitwidth \(\text{mean}(b)\) per layer.
14B and 32B models resemble in their preference.
Some early layers throughout the different layers except value projection layers are pushed towards lower \(b\).
The layers in FFN, especially gate and up projection layers, are relatively robust to the noise compared to the others.
The most sensitive layers on average are value, key and down projection layers.

We validate the effectiveness of per-layer mixed-precision map based on \(b\) via noise injection against baseline methods: manual and random maps.
For manual maps, we consider per-linear-type mapping where specified layers are in MXFP8 while the others are in NVFP4.
Specifically, we consider \{`qkvod', `vod', `d', `o', `v'\} in MXFP8 as manual maps.
Random and noise injection maps are sampled following the FLOPs ratio.
For random map, we greedily set layers as NVFP4 in random order, until NVFP4 FLOPs ratio lands within acceptance range.
For noise injection map, we conduct binary search on the criteria \(\tau\), where layers with \(\text{mean}(b)\le\tau\) are set as NVFP4.

\begin{figure*}[tb]
    \centering
    \includegraphics[width=0.85\linewidth]{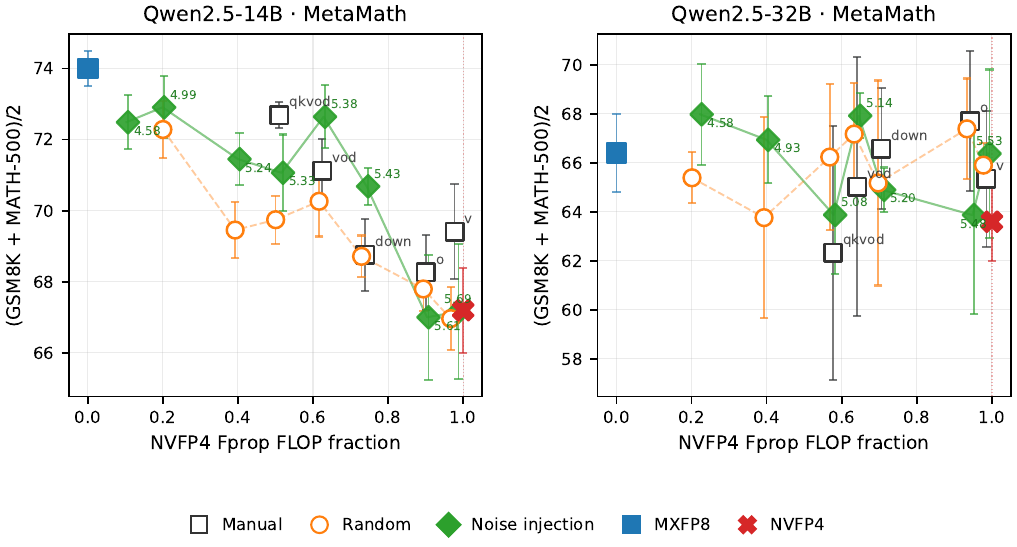}
    \caption{Benchmark results for Qwen2.5-\{14B,32B\} models in math domain, across various NVFP4 FLOPs ratio.
    Mean and standard deviation for 3 different training runs.
    \{`qkvod', `vod', `down', `o', `v'\} notates the linear layers in MXFP8 in manual mapping.
    Decimals notate \(\tau\) values to decide per-layer Fprop datatype.
}
    \label{fig:pareto_math}
    \vspace{0.1in}
\end{figure*}

Figure~\ref{fig:pareto_math} shows the pareto plot on two different models in math domain.
The gap between (FM8, DN4) and (FN4, DN4) is larger on the 14B model than 32B model.
The threshold \(\tau\) is higher on 14B model at similar level of NVFP4 FLOPs ratio.
It is consistent with the accuracy gap, given that the resulting \(b\) is larger on 14B model.
It suggests that noise injection yields \(b\) following the sensitivity of the model.

Manual mapping allows higher accuracy in some cases, but the map is not generalizable.
For example, `qkvod' yields the best accuracy on 14B model, but at the same time the worst accuracy on 32B model.

The proposed method with \(\tau= 4.585\) yields consistently competitive accuracy across models.
Floating \(\tau\) also yields consistent evaluation results given NVFP4 FLOPs ratio less than \(0.8\).
First, on 14B model where Fprop precision matters, the proposed method allows consistently higher-quality model compared to random baseline.
Second, the proposed method yields standard deviation within range, unlike manual and random baselines where standard deviation gets much larger in some cases.

\subsection{Ablation study}
\label{sec:ablation}

\begin{table}[tb]
  \centering
  \caption{
  Consistency of per-layer mixed-precision maps based on phase 1 training artifact.
  Qwen2.5-14B model is trained with noise injection, for \{MetaMathQA (`M'), CodeFeedback (`C')\} datasets and 3 different seeds \{7, 42, 1319\}.
  \(\tau\) value is decided to fit NVFP4 FLOPs ratio 0.63.
  Jaccard \(J(A, B)\) on the per-layer datatype is reported.
}
  \label{tab:map-reuse}
  \setlength{\tabcolsep}{4pt}
  \vskip 0.1in
  \begin{center}
  \begin{small}
  \begin{sc}
  \begin{tabular}{l c c c}
    \toprule
     & A & B & \(J(A, B)\) \\
    \midrule
    \multirow{3}{*}{MetaMathQA} & M,7 & M,42 & 0.941 \\
     & M,7 & M,1319 & 0.957 \\
     & M,42 & M,1319 & 0.941 \\
    \midrule
    \multirow{3}{*}{CodeFeedback} & C,7 & C,42 & 0.988 \\
     & C,7 & C,1319 & 0.975 \\
     & C,42 & C,1319 & 0.975 \\
    \midrule
    \multirow{3}{*}{Cross-dataset} & M,7 & C,7 & 0.731 \\
     & M,42 & C,42 & 0.745 \\
     & M,1319 & C,1319 & 0.740 \\
    \bottomrule
  \end{tabular}
  \end{sc}
  \end{small}
  \end{center}
  \vskip -0.1in
\end{table}

\textbf{Phase 1, reusability.}
The proposed training comprises 2 phases: phase 1 with noise injection, and phase 2 without noise injection in fixed mixed-precision setup.
Here we discuss if we can reuse artifacts of phase 1 training across multiple seeds.
Table~\ref{tab:map-reuse} shows that the resulting per-layer datatype is consistent across seeds for each training dataset.
In contrast, Jaccard of cross-dataset is \(< 75\%\).
We reuse per-layer datatype over multiple seeds for each dataset.

\textbf{Phase 1, rounded normal \(R\) mitigates underflow.}
During phase 1 training, both the gradient \(\nabla_b\) and the loss \(\lambda\mathcal L_b\) updates the bitwidth parameter \(b\).
Consider PQN underflow during training, specifically \(q(\hat X)_{ij} = q(X)_{ij}\;|\;R_{ij}\neq 0\).
Then \(\nabla_b = f(b, \alpha, R, \nabla_Y, \widetilde W)\) becomes a wrongful signal:
Only \(R_{ij}\;|\;q(\hat X)_{ij}\neq q(X)_{ij}\) affects \(\nabla_Y\),
while \(\nabla_b\) uses \(R\) as-is without addition.

Table~\ref{tab:underflow} shows that the approximated rounded normal \(R\rsimdots \lfloor\mathcal N(0,1)/2\rceil\) mitigates underflow of PQN.
At 5.5-bit, PQN with uniform \(R\) underflows for 46\% while rounded normal counterpart underflows much less at 10\%.
Rounded normal \(R\) allows PQN with \(\approx\)1.5-bit larger \(b\) compared to uniform counterpart at similar underflow rate.

\begin{table}[tb]
\centering
\caption{Underflow ratio of PQN with respect to the distribution of \(R\).
32 samples of \(X\sim\mathcal N(0,1)\in\mathbb R^{64\times 256}\) are used as simulated input activation.}
\label{tab:underflow}
\vskip 0.1in
\begin{center}
\begin{small}
\begin{sc}
\begin{tabular}{l cc}
\toprule
\(b\) & \(\mathcal U(-0.5, 0.5)\) & \(\lfloor\mathcal N(0, 1)/2\rceil\) \\
\midrule
5.0 & 0.35 & 0.04 \\
5.5 & 0.46 & 0.10 \\
6.0 & 0.55 & 0.19 \\
6.5 & 0.64 & 0.30 \\
7.0 & 0.71 & 0.41 \\
\bottomrule
\end{tabular}
\end{sc}
\end{small}
\end{center}
\vskip -0.1in
\end{table}

\begin{table}[tb]
\centering
\caption{Effect of train length and continuous training of Qwen2.5-32B model on MetaMathQA training.
Split \(s{S}d{D}\) notates \(S\times\) 10k samples used for phase 1 training followed by \(D\times\) 10k samples for phase 2 training.
\(s1d1\) is the default setup.
`re' and `cont' refers to phase 2 training strategy.
`re' refers to training from scratch, using only per-layer mixed-precision map.
`cont' refers to continuous training.
`loss' is average of final 7 train losses.
We report mean and standard deviation across 3 different runs.
}
\label{tab:sdh-32b}
\setlength{\tabcolsep}{3pt}
\vskip 0.1in
\begin{center}
\begin{small}
\begin{sc}
\begin{tabular}{ll ccc}
\toprule
kind & split & loss \(\downarrow\) & GSM8k & MATH-500\\
\midrule
re & \(s1d1\) & \(0.170\pm0.007\) & \(76.6\pm2.1\) & \(59.3\pm1.8\) \\
cont  & \(s1d1\) & \(0.144\pm0.001\) & \(70.7\pm3.4\) & \(58.8\pm1.3\) \\
\midrule
re & \(s1d3\) & \(0.210\pm0.003\) & \(79.7\pm1.3\) & \(59.9\pm1.6\) \\
re & \(s2d2\) & \(0.224\pm0.010\) & \(77.3\pm1.8\) & \(61.0\pm1.5\) \\
re & \(s3d1\) & \(0.223\pm0.012\) & \(66.4\pm16.1\) & \(61.3\pm1.7\) \\
cont  & \(s1d3\) & \(0.185\pm0.001\) & \(68.2\pm9.8\) & \(55.9\pm2.1\) \\
cont  & \(s2d2\) & \(0.184\pm0.002\) & \(62.0\pm6.4\) & \(54.5\pm4.1\) \\
cont  & \(s3d1\) & \(0.164\pm0.001\) & \(67.0\pm4.8\) & \(55.1\pm1.0\) \\
\bottomrule
\end{tabular}
\end{sc}
\end{small}
\end{center}
\vskip -0.1in
\end{table}

\textbf{Phase 2, train from scratch or continue.}
After phase 1 training, we can either
use per-layer datatype decision only and train from scratch,
or reuse the trained \(\widetilde W\) as-is.
Table~\ref{tab:sdh-32b} shows the comparison on varying length of training.

Continuous training yields lower mean and variation on train loss compared to re-training.
Benchmark accuracy, however, is consistently lower than retraining with high standard deviation in many cases.
Retrain and `s3d1' leads to high variance on GSM8k accuracy.
It implies that short phase 2 train-from-scratch should be refrained from.

\begin{table}[tb]
\centering
\caption{Hyperparameter robustness under the stated scale rule
\(\sigma=\kappa/r\) and \(\eta_{\mathrm{eff}}=\eta\kappa\).
Qwen2.5-14B-Instruct model is trained with \(\eta_{\mathrm{eff}}=2\times10^{-4}\).
Mean and standard deviation on 3 different seeds are reported.
}
\label{tab:peft-scale-kr}
\vskip 0.1in
\begin{center}
\begin{small}
\begin{sc}
\begin{tabular}{cc ccc}
\toprule
\(\kappa\) & \(r\) & loss \(\downarrow\) & GSM8k & MATH-500 \\
\midrule
32  & 32  & \(0.332\pm0.017\) & \(86.4\pm0.5\) & \(67.0\pm0.6\) \\
32  & 128 & \(0.352\pm0.002\) & \(86.8\pm0.2\) & \(67.1\pm1.3\) \\
128 & 32  & \(0.334\pm0.013\) & \(87.6\pm1.3\) & \(68.1\pm0.1\) \\
128 & 128 & \(0.360\pm0.009\) & \(86.3\pm0.6\) & \(66.6\pm2.4\) \\
\bottomrule
\end{tabular}
\end{sc}
\end{small}
\end{center}
\vskip -0.1in
\end{table}

\textbf{LR scale rule.}
Section~\ref{sec:eff_lr} suggested scale rule on effective learning rate,
\(\eta_\text{eff} = \eta\kappa\) with \(\sigma=\kappa/r\) for Adam-like optimizer.
Table~\ref{tab:peft-scale-kr} shows that the suggested learning rate scale rule holds.
Specifically, different \(\eta\) values following the scale rule and two different \(\kappa\in\{32, 128\}\) does not affect training loss.
In contrast, LoRA rank \(r\) does affect training loss,
where larger \(r\) results in larger and less variant loss.
The resulting benchmark accuracy mostly overlap each other across multiple training runs with different \(\kappa\) and \(r\).

\section{Limitation}
\label{sec:limitation}
The mixed-precision map is dataset-specific and needs an additional fine-tune per model and dataset.
Per-token scaling is adopted across training, but validated only for inference.
The proposed method is not always faster than baseline methods QLoRA and FALQON, especially when the model or batch size is smaller.
Experiments cover Qwen2.5-\{14B,32B\} model on a single GPU (RP6B).

\newpage
\bibliography{falqon_amp}
\bibliographystyle{mlsys2025}

\newpage
\appendix

\section{Results on CodeFeedback}
\label{sec:codefeedback}
\begin{table*}[tb]
\caption{Benchmark results of Qwen2.5-\{14B,32B\} models, finetuned on code domain.
The reported accuracy numbers are mean and standard deviation over 3 different training runs.
`\(\rho(FN4)\)' refers to FLOPs ratio of NVFP4 over Fprop layers in the given model.
}
\label{tab:main-quality-code}
\vskip 0.1in
\begin{center}
\begin{small}
\begin{sc}
\begin{tabular}{l cccc cccc}
\toprule
 & \multicolumn{4}{c}{14B} & \multicolumn{4}{c}{32B} \\
\cmidrule(lr){2-5} \cmidrule(lr){6-9}
Method & HumanEval & MBPP & \(\tau\) & \(\rho(FN4)\) & HumanEval & MBPP & \(\tau\) & \(\rho(FN4)\) \\
\midrule
QLoRA & 77.4\(\pm1.1\) & 75.1\(\pm0.4\) & -- & 0 & 85.4\(\pm0.6\) & 84.1\(\pm0.4\) & -- & 0 \\
FALQON & 80.1\(\pm2.8\) & 75.8\(\pm1.0\) & -- & 0 & 84.4\(\pm2.5\) & 83.9\(\pm1.1\) & -- & 0 \\
(FM8, DN4) & 79.7\(\pm1.5\) & 71.9\(\pm4.5\) & -- & 0 & 81.5\(\pm1.3\) & 84.6\(\pm0.2\) & -- & 0 \\
(FN4, DN4) & 75.2\(\pm1.5\) & 73.7\(\pm1.4\) & -- & 1 & 82.1\(\pm1.4\) & 83.0\(\pm0.2\) & -- & 1 \\
Ours, abs & 77.2\(\pm1.5\) & 76.0\(\pm1.8\) & 4.585 & 0.683 & 86.0\(\pm2.2\) & 84.7\(\pm0.4\) & 4.585 & 0.301 \\
Ours, mid & 77.6\(\pm3.1\) & 75.9\(\pm1.2\) & 4.484 & 0.629 & 82.5\(\pm2.1\) & 83.3\(\pm0.8\) & 5.076 & 0.645 \\
Ours, high & 75.8\(\pm0.9\) & 73.2\(\pm3.7\) & 5.109 & 0.904 & 83.9\(\pm1.3\) & 83.1\(\pm1.0\) & 5.457 & 0.946 \\
\bottomrule
\end{tabular}
\end{sc}
\end{small}
\end{center}
\vskip -0.1in
\end{table*}
\begin{figure*}[tb]
    \centering
    \includegraphics[width=0.85\linewidth]{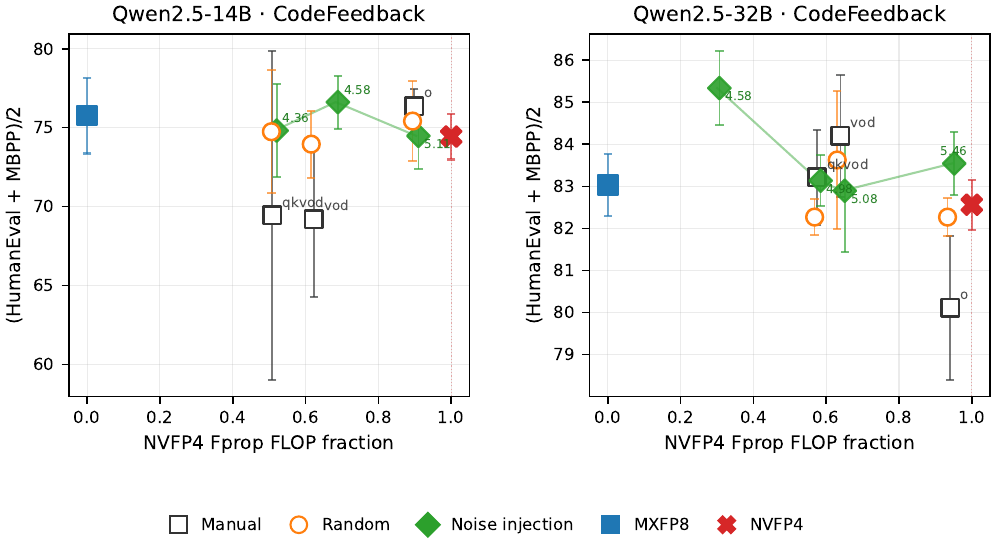}
    \caption{Benchmark results for Qwen2.5-\{14B,32B\} models in code domain, across various NVFP4 FLOPs ratio.
    Mean and standard deviation for 3 different training runs.
    \{`qkvod', `vod', `down', `o', `v'\} notates the linear layers in MXFP8 in manual mapping.
    Decimals notate \(\tau\) values to decide per-layer Fprop datatype.
    }
    \label{fig:pareto_code}
    \vspace{0.1in}
\end{figure*}
Table~\ref{tab:main-quality-code} reports evaluation results in code domain.

Figure~\ref{fig:pareto_code} shows the pareto plot on CodeFeedback dataset, similar to Figure~\ref{fig:pareto_math}.
The gap between (FM8, DN4) and (FN4, DN4) is smaller than MetaMathQA counterpart.
The manual map leads to inconsistent accuracy across model size.

\section{Fully-quantized training methods}
\label{sec:fqt-methods}
\begin{table*}[t]
\caption{Reduction dimension of input activation \(X\) for each fully-quantized training (FQT) method.
}
\label{tab:reduction_fqt}
\vskip 0.1in
\begin{center}
\begin{small}
\begin{sc}
\begin{tabular}{lcccc}
\toprule
\(X\) as in training & Fprop & Wgrad & Outer scale & Note \\
\midrule
NVIDIA & NVFP4/\((1\times 16)\) & NVFP4/\((16\times 1)\) & FP32/tensor & \text{RHT, per-tensor outer scale} \\
Composer 2 & NVFP4/\((1\times 16)\) & MXFP8/\((32\times 1)\) & FP32/token & Wgrad MXFP8 \\
FALQON & FP8/tensor & FP8/tensor & FP32/tensor & Per-tensor outer scale \\
Ours (NVFP4 Fprop) & NVFP4/\((1\times 16)\) & NVFP4/\((1\times 16)\) & FP32/token & Pre-computed \(XA\) \\
Ours (MXFP8 Fprop) & MXFP8/\((1\times 32)\) & MXFP8/\((1\times 32)\) & FP32/token & Pre-computed \(XA\) \\
\bottomrule
\end{tabular}
\end{sc}
\end{small}
\end{center}
\vskip -0.1in
\end{table*}

Table~\ref{tab:reduction_fqt} summarizes FQT methods.
The proposed method allows fixed reduction axis for input activation \(X\) across training loop.
While the other methods compute \(\nabla_W = X^\top \nabla_Y\) without LoRA,
FALQON math pre-computes \(XA\) during Fprop and use it as-is in \(\nabla_B = (XA)^\top \nabla_Y\).


\end{document}